\documentclass[11pt]{article}
\usepackage[preprint]{acl}
\usepackage{times}
\usepackage{latexsym}
\usepackage[T1]{fontenc}
\usepackage[utf8]{inputenc}
\usepackage{microtype}
\usepackage{inconsolata}
\usepackage{amsmath,amssymb}
\newtheorem{proposition}{Proposition}
\newenvironment{proof}{\par\noindent\textit{Proof.}\ \ignorespaces}
  {\unskip\nobreak\hfill\rule{0.6em}{0.6em}\par}
\usepackage{booktabs,tabularx,array}
\usepackage{xcolor}
\usepackage{graphicx}
\usepackage{algorithm}

\NewDocumentCommand{\zeping}
{ mO{} }{\textcolor{blue}{\textsuperscript{\textit{zeping}}\textsf{\textbf{\small[#1]}}}}

\definecolor{epicoFieldBlue}{RGB}{45,64,120}

\newcommand{\method}{\textsc{Crisp}}

\title{Beyond the Rollout Group: Training Language Agents with Credit from Past Decisions}
\author{
  \textbf{Mingxuan Jiang}$^{1,*}$ \quad
  \textbf{Keyang Chen}$^{1,*}$ \quad
  \textbf{Zeping Li}$^{1}$ \quad
  \textbf{Liming Liu}$^{2}$ \\
  \textbf{Yiwen Zhao}$^{1}$ \quad
  \textbf{Yifan Wang}$^{1}$ \quad
  \textbf{Jiehui Li}$^{1}$ \quad
  \textbf{Hongyi Nie}$^{3,\dagger}$ \quad
  \textbf{Tian Qi}$^{4,\dagger}$ \quad
  \textbf{Cheng Ye}$^{4}$ \\[0.5em]
  $^{1}$Fudan University \quad
  $^{2}$Tsinghua University \\
  $^{3}$Northwestern Polytechnical University \\
  $^{4}$Shanghai Dewu Information Group Co., Ltd. \\[0.3em]
  \texttt{hy\_nie@mail.nwpu.edu.cn} \quad
  \texttt{qitian@dewu.com} \\[0.2em]
  {\small $^{*}$Equal contribution. \quad
  $^{\dagger}$Corresponding authors.}
}
\begin{document}
\maketitle
\begin{abstract}
In reinforcement learning for language agents, the current
rollout group can provide too few comparable actions for
informative step-level credit assignment.
Past rollouts offer additional references, but their outcomes
must be interpreted in relation to the current decision
context and action.
We introduce \method{}, which turns past action--outcome
relationships into signed credit for current responses.
Inspired by instance-based learning theory, \method{} retrieves
comparable past turns using the decision question and decision
conditions, and relates their actions to the current choice
through a policy-conditioned action kernel.
Credit reflects whether the current action aligns more strongly
with actions from successful or failed rollouts, allowing the
same historical references to support different update
directions for different current actions.
Our analyses show that these historical comparisons complement
current-group supervision and provide informative evaluations
of newly sampled responses.
Experiments on WebShop, ALFWorld, and Search QA demonstrate
that \method{} achieves competitive performance across
all three benchmarks.
\end{abstract}

\section{Introduction}
\label{sec:intro}

\begin{figure}[t]
    \centering
    \includegraphics[width=\columnwidth]{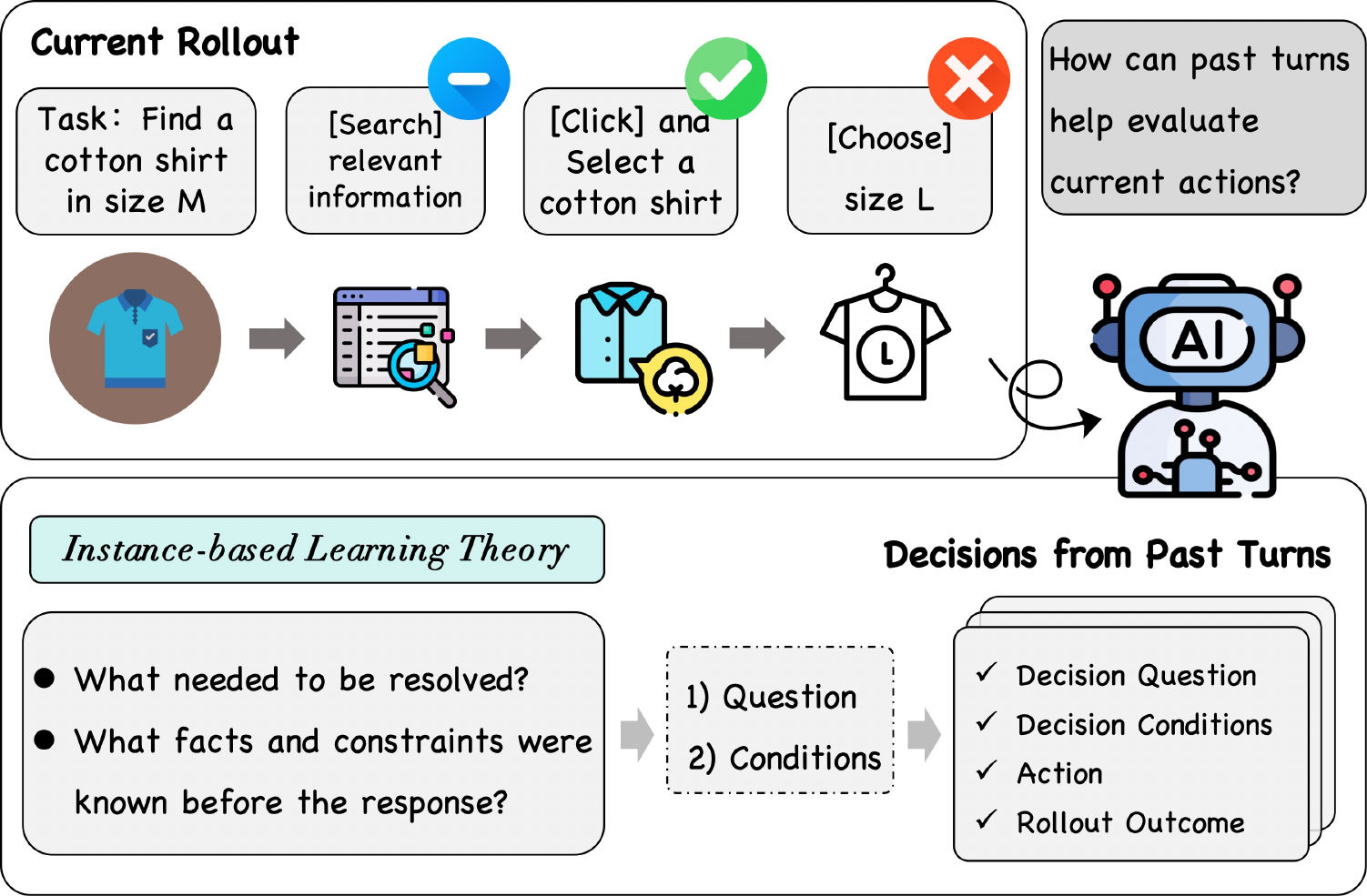}
    \caption{Inspired by instance-based learning theory \citep{gonzalez2003instance},
    we use the \emph{decision question} and \emph{decision conditions} to identify useful past turns that can inform credit assignment.}
    \label{fig:motivation}
\end{figure}

Multi-turn reinforcement learning (RL) has enabled language agents to learn through interaction with external environments, including web navigation and successive information searches \citep{wei-etal-2025-webagent,jin2025search}. Many approaches seek to derive fine-grained, step-level credit from trajectory-level outcome rewards \citep{zhao2026towards, wang2026enhancing}. Recent methods use feedback from current rollouts to guide policy updates toward useful intermediate decisions and improve task performance \citep{feng2025gigpo, li2026ecpo}. However, when credit is estimated through local action comparisons, a finite rollout group may provide too few alternatives for evaluating a decision. Only one distinct action may be observed at a state, leaving no local alternative against which to assess its return \citep{wang2026rtmc}. Obtaining such comparisons by sampling additional continuations from intermediate states incurs substantial rollout cost \citep{yao2026graft}. This motivates reusing past rollouts to seek missing comparisons in interactions already collected during training.

In practice, fine-grained credit has been constructed from comparisons within the current rollout group \citep{feng2025gigpo,li2026ecpo} and from progress estimates based on previously collected trajectories \citep{zhang2026t2spo,wang2025spa}.
When past turns are used to supplement current-rollout feedback, differences between past and current decision contexts can lead to misleading credit for the current action.
Even when past and current turns address similar questions in similar contexts, their actions may differ. This difference makes it difficult to determine whether historical feedback supports reinforcing or discouraging the current action. 
We therefore ask: \emph{How can we identify useful past turns and use their feedback to assign credit to current actions?}

We propose \textsc{Crisp} (\underline{Cr}ed\underline{i}t A\underline{s}signment from \underline{P}ast Decisions for Policy Optimization), which extends step-level credit assignment beyond the current rollout group. To identify these turns, we draw on instance-based learning theory (IBLT), which describes how people evaluate choices using past situation--decision--utility instances \citep{gonzalez2003instance}. Guided by this view, we represent each decision context with a \emph{decision question} and \emph{decision conditions}. The question specifies what needs to be resolved, while the conditions capture the facts and constraints known before acting. For example, a question about which size to select is paired with the requested size and available options (Figure~\ref{fig:motivation}). We use these fields to retrieve comparable turns from earlier training iterations, together with their recorded actions and rollout outcomes.

To turn the retrieved feedback into credit for the current action, \textsc{Crisp} uses a \emph{policy-conditioned action kernel} to measure compatibility between past and current actions. The kernel estimates whether a small update reinforcing the current action would also increase a past action's likelihood. When both outcomes are represented, we contrast compatibility with actions from successful and failed rollouts. Stronger average compatibility with the former yields positive credit; stronger compatibility with the latter yields negative credit. Equal average compatibility yields zero credit, even when most retrieved rollouts succeeded. The normalized credit augments the advantage of the current response.
Our contributions are fourfold:
\begin{itemize}
    \item We identify a gap between the comparison evidence available within current rollout groups and that recoverable from past decisions.

    \item Inspired by IBLT, we represent decision contexts through the \emph{decision question} and \emph{decision conditions} to retrieve comparable past turns across training iterations.

    \item We develop a policy-conditioned action kernel to compare past and current actions. Success--failure contrasts in action compatibility yield signed credit that supplements current-rollout advantages.

    \item Experiments demonstrate competitive performance across three
    benchmarks. Analyses show that historical credit complements
    current-group supervision and distinguishes responses by
    continuation success.
\end{itemize}
\newpage

\begin{figure*}[t]
    \centering
    \includegraphics[width=\textwidth]{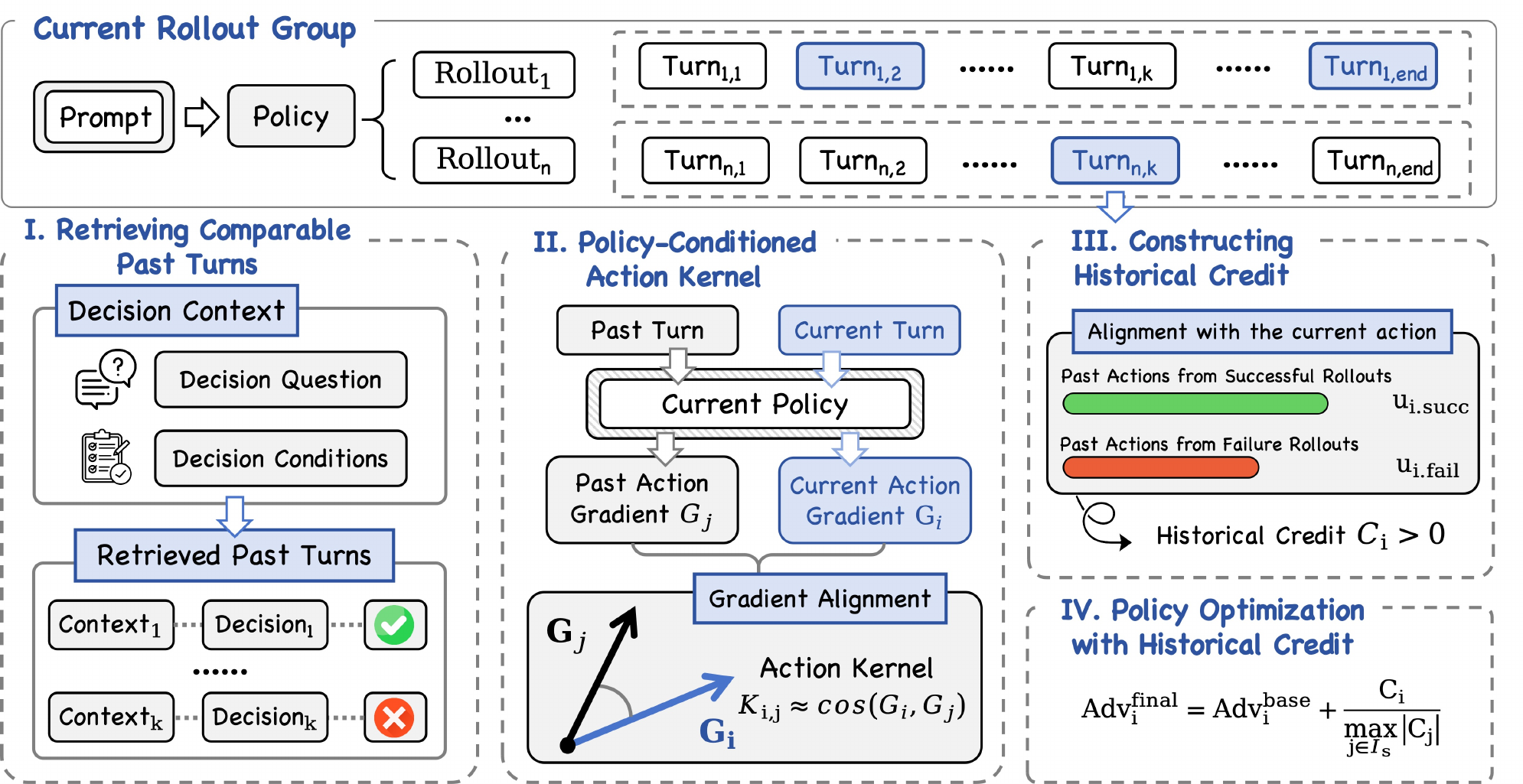}
    \caption{
        \textbf{Overview of \method{}.}
        \textbf{(I)} We retrieve comparable past turns using the
        decision question and decision conditions.
        \textbf{(II)} A policy-conditioned action kernel compares
        current and past actions.
        \textbf{(III)} Contrasting the current action's weighted
        mean compatibility with actions from successful and failed
        rollouts yields signed historical credit.
        \textbf{(IV)} Credit is normalized across the current
        rollout batch and added to the current response's advantage.
    }
    \label{fig:overview}
\end{figure*}
\section{Related Work}
\label{sec:related-work}

\subsection{Credit Assignment for Language Agents}

Credit assignment methods differ in how they connect trajectory outcomes to intermediate decisions. DigiRL combines trajectory returns with learned state values to identify advantageous actions for device-control training \citep{bai2024digirl}. Under outcome supervision, GRPO assigns relative advantages to complete rollouts sampled for the same task \citep{shao2024deepseekmath}. GiGPO adds step-level credit by comparing discounted returns following actions at repeated anchor states \citep{feng2025gigpo}. ECPO calibrates estimates supported by few samples and reduces the weight of noisy local comparisons \citep{li2026ecpo}. These local comparisons draw on actions observed within the current rollout group.

Previously collected trajectories also support estimates of task progress or action contribution. T2SPO predicts the remaining distance to success using historical trajectories and derives step credit from changes between consecutive states \citep{zhang2026t2spo}. SPA-RL learns contributions for state--action pairs by fitting their sum to trajectory rewards \citep{wang2025spa}.

GAR provides a related use of gradient signals, augmenting rewards for verified reasoning rollouts through gradient--activation alignment with expert solutions \citep{zheng-etal-2026-gradients}. \method{} uses a policy-conditioned action kernel to relate current actions to retrieved past actions, combining their compatibility with past rollout outcomes to assign signed credit.

\subsection{Reusing Past Experience for Language Agents}

Past experience can guide action generation and exploration. Reflexion carries verbal reflections across trials \citep{shinn2023reflexion}, while MemRL learns retrieval utilities from environmental rewards with a frozen language model \citep{zhang2026memrl}. During policy training, EMPO$^2$ uses reflective tips to guide exploration and trains the policy both with and without these tips \citep{liu2026empo2}. SkillRL distills strategies and failure lessons into a skill library that guides subsequent rollouts and evolves alongside the policy \citep{xia2026skillrl}.

SLEA-RL combines experience retrieval with step-level credit assignment \citep{wang2026slea}. It retrieves strategies and failure warnings before action generation, while computing local advantages from discounted returns at similar observations within the current rollout group. \method{} retrieves comparable past turns using the \emph{decision question} and \emph{decision conditions}, and uses their recorded actions and outcomes as additional comparison evidence for assigning credit to current actions.
\section{Method}
\label{sec:method}

\subsection{Retrieving Comparable Past Turns}
\label{sec:retrieval}

According to instance-based learning theory (IBLT), people evaluate a new choice by recalling the actions they took in similar situations and the utilities associated with those actions \citep{gonzalez2003instance}.
Drawing on this idea, \method{} uses a summarization model to extract a \emph{decision context} for a current turn from the full public interaction history preceding its response, including the latest observation.
The \emph{decision question} specifies what the agent needs to resolve, such as which product size to select.
The \emph{decision conditions} describe the known facts and constraints relevant to that choice, such as a request for size M and the available sizes S, M, and L.
Using these two fields jointly, we retrieve past turns from earlier training iterations that address similar questions under comparable conditions, together with their recorded actions and episode outcomes.

Within each rollout group, we select the highest-entropy turns for historical comparison under the prescribed credit budget.
We score turn $i$ by the mean next-token entropy of its complete response:
\[
\bar H_i = -\frac{1}{|\mathcal R_i|}
\sum_{\ell\in\mathcal R_i}\sum_{v\in\mathcal V}
p_{i\ell}(v)\log p_{i\ell}(v),
\]
where $\mathcal R_i$ indexes the valid response tokens and $p_{i\ell}$ is the next-token distribution over vocabulary $\mathcal V$ under the pre-update policy $\pi_s$.
After the policy update, we store records from the selected current turns for retrieval in later iterations.

\subsection{Policy-Conditioned Action Kernel}
\label{sec:compatibility}

Retrieval identifies past turns with related decision contexts, but the actions taken in those contexts may differ. We assess action compatibility under the current policy by asking \emph{whether a small update favoring a historical action would also increase the current action's likelihood}. Let $A_i$ and $A_j$ denote the token positions corresponding to the current and historical actions, respectively. We evaluate both actions under the same pre-update policy $\pi_s$, conditioning each token on its original prefix.

To examine this relationship, consider a hypothetical update to the output head $U$, the linear map from hidden representations to vocabulary logits. We hold the hidden representations fixed for this local analysis. For $k\in\{i,j\}$, let $L_k(U)$ denote the sum of log-probabilities assigned to the tokens in $A_k$. Its gradient at the current head $U_s$,
$G_k=\left.\nabla_U L_k(U)\right|_{U=U_s}$,
gives a direction for increasing the action's log-likelihood. A small gradient-ascent step $\eta G_j$ changes the current action's log-likelihood as
\[
\begin{aligned}
&L_i(U_s+\eta G_j)-L_i(U_s)\\
&\qquad=\eta\langle G_i,G_j\rangle_F+O(\eta^2),
\end{aligned}
\]
where $\eta>0$ is the step size and $\langle\cdot,\cdot\rangle_F$ denotes the Frobenius inner product, the sum of elementwise products of two matrices \citep{bright2025matrix}. Thus, a positive inner product implies that favoring the historical action also increases the current action's likelihood for a sufficiently small step. Proposition~\ref{prop:head-compatibility} in Appendix~\ref{app:kernel} gives a sufficient condition on the step size.

To compare update directions independently of gradient magnitudes, we use cosine similarity \citep{albalak2023improving,xia2024less}. The output-head gradients are sums of outer products, allowing TensorSketch to compute compact representations directly from forward-pass quantities without constructing the full gradient matrices \citep{pham2013fast,diao2018sketching}. Using a shared, fixed sketch map $\operatorname{TS}$, we define the \emph{action kernel} as
\begin{equation}
\begin{aligned}
K_{ij}
&=\cos\!\left(\operatorname{TS}(G_i),
             \operatorname{TS}(G_j)\right)\\
&\approx
\frac{\langle G_i,G_j\rangle_F}
{\|G_i\|_F\,\|G_j\|_F},
\end{aligned}
\label{eq:action-kernel}
\end{equation}
where $\|\cdot\|_F$ denotes the Frobenius norm. The gradient expression and sketch computation are detailed in Appendix~\ref{app:kernel}.

Although both actions are evaluated under $\pi_s$, historical outcomes were observed under earlier policies. We downweight records whose action-token log-probabilities have changed more since collection. For historical record $j$, let $\ell^{\mathrm{src}}_{j,u}$ and $\ell^s_{j,u}$ denote the log-probabilities of the same token under its collection policy and $\pi_s$, respectively, evaluated using its original prefix. We measure this change by $d_j$ and define the record weight $\omega_j$ as
\begin{equation}
\begin{aligned}
d_j
&=\frac{1}{|A_j|}
  \sum_{u\in A_j}
  \bigl(\ell^s_{j,u}-\ell^{\mathrm{src}}_{j,u}\bigr)^2,\\
\omega_j
&=\frac{1}{1+d_j}.
\end{aligned}
\label{eq:drift}
\end{equation}
Thus, $K_{ij}$ measures alignment between the two action-update directions, while $\omega_j$ weights the historical record when constructing credit in Section~\ref{sec:credit}.

\subsection{From Action Kernel to Signed Credit}
\label{sec:credit}

We construct signed credit by comparing the current action's compatibility with actions from successful and failed episodes. For a current turn $i$, we use valid retrieved records with well-defined compatibility scores and drift weights, requiring at least two records to compute credit. Let $Y_j\in\{0,1\}$ indicate whether the episode containing record $j$ succeeded.

To account for the retrieved set's overall success rate, we center each outcome by the drift-weighted success rate of this retrieved set, then weight the deviation by $\omega_j K^+_{ij}$, where $K^+_{ij}=\max(K_{ij},0)$. Setting negative compatibility scores to zero prevents them from reversing the sign of a centered outcome. The local success rate $\bar Y_i$ and raw historical credit $C_i$ are
\begin{equation}
\begin{aligned}
\bar Y_i
&= \frac{\sum_j \omega_j Y_j}{\sum_j \omega_j},\\
C_i
&= \operatorname{mean}_j\!\left[
    \omega_j K^+_{ij}(Y_j-\bar Y_i)
\right],
\end{aligned}
\label{eq:raw-credit}
\end{equation}
where $j$ ranges over all valid retrieved records, including those with $K_{ij}\leq 0$.

Proposition~\ref{prop:historical-credit} in Appendix~\ref{app:kernel} shows that this centered credit is proportional to the weighted covariance between positive compatibility and episode success:
\[
C_i=\bar\omega_i\,\operatorname{Cov}_{\omega}(K^+_{ij},Y_j),
\]
where $\bar\omega_i=\operatorname{mean}_j\omega_j$ and the covariance uses record weights normalized to sum to one. Thus, a high historical success rate alone does not give the current action positive credit.

When the retrieved records include both outcomes, let $\mu_{i,\mathrm{succ}}$ and $\mu_{i,\mathrm{fail}}$ denote the drift-weighted means of $K^+_{ij}$ over records from successful and failed episodes, respectively.
The covariance identity then gives
\[
C_i=\bar\omega_i\,\bar Y_i(1-\bar Y_i)
    \bigl(\mu_{i,\mathrm{succ}}-\mu_{i,\mathrm{fail}}\bigr).
\]
The credit is positive when the mean for successful episodes is higher, negative when the mean for failed episodes is higher, and zero when the means are equal.
If all retrieved records have the same outcome, centering also gives $C_i=0$.

\begin{table*}[!t]
\centering
\fontsize{8}{9.2}\selectfont
\setlength{\tabcolsep}{1.2pt}
\renewcommand{\arraystretch}{1.12}
\setlength{\fboxsep}{2.5pt}

\renewcommand{\tabularxcolumn}[1]{m{#1}}

\newlength{\mainheadershift}
\setlength{\mainheadershift}{\arraystretch\baselineskip}
\addtolength{\mainheadershift}{\aboverulesep}
\addtolength{\mainheadershift}{\cmidrulewidth}
\addtolength{\mainheadershift}{\belowrulesep}
\setlength{\mainheadershift}{.5\mainheadershift}

\newcommand{\resultcell}[2]{%
  \mbox{#1\raisebox{-0.15ex}{%
    \scalebox{0.7}{\fontsize{8}{8}\selectfont\(\pm\)#2}}}%
}

\begin{tabularx}{\textwidth}{@{}
  >{\raggedright\arraybackslash}m{0.22\textwidth}
  @{\hspace{3pt}\vrule width .4pt\hspace{3pt}}
  *{2}{>{\centering\arraybackslash}m{0.09\textwidth}}
  @{\hspace{3pt}\vrule width .4pt\hspace{3pt}}
  *{7}{>{\centering\arraybackslash}X}@{}}
\toprule
\multicolumn{1}{@{}c@{\hspace{3pt}\vrule width .4pt\hspace{3pt}}}{%
  \raisebox{-\mainheadershift}[0pt][0pt]{\textbf{Method}}%
}
& \multicolumn{2}{c}{\textbf{WebShop}}
& \multicolumn{7}{c}{\textbf{ALFWorld}} \\
\cmidrule(lr){2-3}\cmidrule(l){4-10}
& Task Score & Success (\%)
& All & Pick & Look & Clean & Heat & Cool & Pick2 \\
\midrule
\multicolumn{10}{@{}l@{}}{\colorbox{black!8}{\makebox[\dimexpr\textwidth-2\fboxsep\relax][l]{\strut\hspace{3pt}\itshape Qwen3-4B}}} \\
GRPO \citep{shao2024deepseekmath} & \resultcell{80.42}{0.61} & \resultcell{70.13}{1.15} & \resultcell{71.67}{1.49} & \resultcell{89.52}{1.65} & \resultcell{64.10}{4.44} & \resultcell{61.73}{2.14} & \resultcell{79.17}{3.61} & \resultcell{60.00}{4.00} & \resultcell{68.06}{6.36} \\
GiGPO \citep{feng2025gigpo} & \resultcell{81.09}{0.23} & \resultcell{71.07}{1.03} 
& \resultcell{88.33}{2.06}
& \resultcell{100.00}{0.00}
& \resultcell{74.36}{4.44}
& \resultcell{93.83}{2.14}
& \resultcell{87.50}{6.25}
& \resultcell{77.33}{6.11}
& \resultcell{84.72}{2.41} \\
SkillRL \citep{xia2026skillrl}  & \resultcell{72.55}{1.67} & \resultcell{59.87}{1.70} & \resultcell{74.52}{1.65} & \resultcell{90.48}{3.30} & \resultcell{74.36}{4.44} & \resultcell{71.60}{4.28} & \resultcell{77.08}{3.61} & \resultcell{57.33}{6.11} & \resultcell{70.83}{4.17} \\
ECPO \citep{li2026ecpo} & \resultcell{83.91}{1.22} & \resultcell{74.27}{1.14} & \resultcell{\textbf{91.43}}{0.71}
& \resultcell{96.19}{1.65}
& \resultcell{79.49}{4.44}
& \resultcell{96.30}{3.70}
& \resultcell{95.83}{3.61}
& \resultcell{84.00}{4.00}
& \resultcell{90.28}{2.41} \\
\textbf{\method\ (Ours)} & 
\resultcell{\textbf{86.09}}{0.96} & \resultcell{\textbf{77.07}}{0.81} & \resultcell{90.95}{1.80}
& \resultcell{100.00}{0.00}
& \resultcell{76.92}{7.69}
& \resultcell{95.06}{2.14}
& \resultcell{91.67}{3.61}
& \resultcell{82.67}{4.62}
& \resultcell{88.89}{2.41} \\
\midrule
\multicolumn{10}{@{}l@{}}{\colorbox{black!8}{\makebox[\dimexpr\textwidth-2\fboxsep\relax][l]{\strut\hspace{3pt}\itshape Qwen3-8B}}} \\
GRPO \citep{shao2024deepseekmath} & \resultcell{81.21}{0.74} & \resultcell{75.47}{0.76} 
& \resultcell{89.05}{1.49}
& \resultcell{97.14}{2.86}
& \resultcell{82.05}{8.88}
& \resultcell{93.83}{2.14}
& \resultcell{83.33}{3.61}
& \resultcell{80.00}{4.00}
& \resultcell{88.89}{4.81} \\
GiGPO \citep{feng2025gigpo} & \resultcell{83.77}{0.77} & \resultcell{75.80}{0.60} & \resultcell{88.33}{1.49} & \resultcell{100.00}{0.00} & \resultcell{76.92}{7.69} & \resultcell{93.83}{2.14} & \resultcell{79.17}{7.22} & \resultcell{70.67}{2.31} & \resultcell{95.83}{0.00} \\
SkillRL \citep{xia2026skillrl} & \resultcell{86.31}{0.35} & \resultcell{73.27}{0.42} & \resultcell{84.29}{1.24} & \resultcell{97.14}{0.00} & \resultcell{84.62}{7.69} & \resultcell{83.95}{2.14} & \resultcell{68.75}{0.00} & \resultcell{76.00}{4.00} & \resultcell{84.72}{2.41} \\
ECPO \citep{li2026ecpo} 
& \resultcell{89.43}{0.74}
& \resultcell{73.73}{0.70}
& \resultcell{\textbf{93.33}}{1.09}
& \resultcell{99.05}{1.65}
& \resultcell{84.62}{7.69}
& \resultcell{100.00}{0.00}
& \resultcell{95.83}{3.61}
& \resultcell{77.33}{4.62}
& \resultcell{97.22}{2.41} \\

\textbf{\method\ (Ours)} & \resultcell{\textbf{91.12}}{0.69} & \resultcell{\textbf{83.53}}{0.58} & \resultcell{91.90}{2.18} & \resultcell{96.19}{3.30} & \resultcell{87.18}{8.88} & \resultcell{100.00}{0.00} & \resultcell{95.83}{3.61} & \resultcell{78.67}{4.62} & \resultcell{90.28}{2.41} \\
\bottomrule
\end{tabularx}
\par\smallskip
\caption{Task performance on WebShop and ALFWorld. On ALFWorld, all policies undergo task-specific supervised fine-tuning before RL (Appendix~\ref{app:alfworld-sft}).}
\label{tab:main}
\end{table*}
\begin{table*}[!t]
\centering
\small
\setlength{\tabcolsep}{4pt}

\newlength{\qaheadershift}
\setlength{\qaheadershift}{\arraystretch\baselineskip}
\addtolength{\qaheadershift}{\aboverulesep}
\addtolength{\qaheadershift}{\cmidrulewidth}
\addtolength{\qaheadershift}{\belowrulesep}
\setlength{\qaheadershift}{.5\qaheadershift}

\begin{tabular*}{\textwidth}{@{\extracolsep{\fill}}l*{8}{c}@{}}
\toprule
\multicolumn{1}{@{\extracolsep{\fill}}c}{%
  \raisebox{-\qaheadershift}[0pt][0pt]{Method}%
}
& \multicolumn{3}{c}{Single-Hop QA}
& \multicolumn{4}{c}{Multi-Hop QA}
& \raisebox{-\qaheadershift}[0pt][0pt]{Avg.} \\
\cmidrule(lr){2-4}\cmidrule(lr){5-8}
& NQ$^\dagger$ & TriviaQA$^\star$ & PopQA$^\star$
& HotpotQA$^\dagger$ & 2Wiki$^\star$ & MuSiQue$^\star$
& Bamboogle$^\star$ & \\
\midrule
\multicolumn{9}{l}{\itshape Qwen2.5-7B-Instruct} \\
Search-R1*  & 39.3 & 61.0 & 39.7 & 37.0 & 40.1 & 14.6 & 36.8 & 38.5 \\
ZeroSearch* & 43.6 & 61.8 & 51.5 & 34.6 & 35.2 & 18.4 & 27.8 & 39.1 \\
StepSearch* & --   & --   & --   & 38.6 & 36.6 & 22.6 & 40.0 & --   \\
EvolveR*    & 43.5 & 63.4 & 44.6 & 38.2 & 42.0 & 15.6 & 54.4 & 43.1 \\
SkillRL & 43.6 & 59.1 & 43.3 & 32.5 & 29.1 & 8.9 & 20.0 & 33.8 \\
GiGPO      & 49.0 & 65.7 & 46.6 & 45.1 & 41.5 & 18.7 & 46.4 & 44.7 \\
ECPO      & 44.5 & 65.7 & 43.7 & 40.6 & 42.4 & 17.7 & 40.0 & 42.1 \\
\midrule
\textbf{\method (Ours)}      & 49.6 & 66.2 & 47.2 & 45.4 & 46.9 & 21.2 & 47.2 & \textbf{46.2} \\
\bottomrule
\end{tabular*}
\caption{Performance on search-augmented QA tasks. \method is trained on NQ and HotpotQA. $\dagger$ and $\star$ denote in-domain and out-of-domain benchmarks. * denotes the results replicated
from \citet{xia2026skillrl}.}
\label{tab:search_qa_results}
\end{table*}

\subsection{Policy Optimization with Historical Credit}
\label{sec:optimization}

We normalize historical credit across the current rollout batch and
add it to the base advantage computed by GRPO. Let $\mathcal I_s$ index the turns with
computed credit and set $M_s=\max_{j\in\mathcal I_s}|C_j|$, with
$M_s=0$ when $\mathcal I_s$ is empty.

We apply the same normalized increment $\Delta_i$ to every valid token
of the current response, including reasoning and action tokens.
With $\mathcal R_i$ denoting these token positions, we compute
\begin{equation}
\begin{aligned}
\Delta_i
&=
\begin{cases}
C_i/M_s, & i\in\mathcal I_s,\ M_s>0,\\
0, & \text{otherwise},
\end{cases}\\
A_{i\ell}^{\mathrm{final}}
&=A_i^{\mathrm{base}}+\Delta_i,
\qquad \ell\in\mathcal R_i.
\end{aligned}
\label{eq:final-advantage}
\end{equation}
We optimize the policy on newly sampled responses using GRPO's clipped
policy objective \citep{shao2024deepseekmath}, with
$A^{\mathrm{final}}$ replacing the original group-relative advantage.
\section{Experiments}
\label{sec:experiments}

\subsection{Experimental Setup}
\label{sec:exp-setup}

\paragraph{Tasks and metrics.} On WebShop \citep{yao2022webshop}, we evaluate Qwen3-4B and Qwen3-8B using task score (0--100) and success rate. The credit-assignment comparisons start from models without task-specific supervised fine-tuning. On ALFWorld \citep{shridhar2021alfworld}, the Qwen3-8B policies start from the same task-specific SFT checkpoint; we report success rate on the in-distribution \texttt{valid\_seen} split. For search-augmented QA, we train Qwen2.5-7B-Instruct on Natural Questions (NQ) and HotpotQA, the training datasets. We report answer exact match (EM) on three single-hop benchmarks (NQ, TriviaQA, and PopQA) and four multi-hop benchmarks (HotpotQA, 2WikiMultiHopQA, MuSiQue, and Bamboogle).

\paragraph{Baselines.} 
GRPO \citep{shao2024deepseekmath} is our direct base
implementation, obtained by disabling the historical
credit increment $\Delta_i$.
GiGPO \citep{feng2025gigpo} constructs step-level advantages
by comparing returns following actions taken at the same
anchor state within the current rollout group.
ECPO \citep{li2026ecpo} calibrates action advantages
and uses return variance to weight the reliability of step-level credit.
To compare alternative ways of reusing past rollouts,
we additionally include SkillRL \citep{xia2026skillrl},
which distills collected trajectories into reusable skills
that guide action selection in subsequent rollouts. Further training and evaluation details are in Appendix~\ref{app:implementation}.

\begin{figure}[t]
    \centering
    \includegraphics[width=\columnwidth]{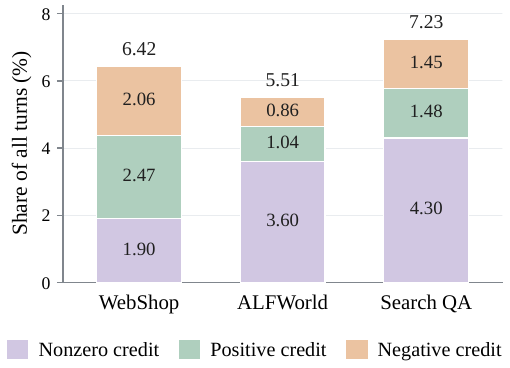}
    \caption{Percentage of all decision turns receiving historical credit. Purple denotes turns with nonzero within-group advantage. Green and orange denote turns with zero within-group advantage that received positive and negative historical credit, respectively.}
    \label{fig:historical-credit-coverage}
\end{figure}

\subsection{Main Results}
\label{sec:main-results}

\paragraph{Results on WebShop and ALFWorld.}
Table~\ref{tab:main} shows that \textsc{Crisp}
achieves the best WebShop task score and success rate
among the evaluated methods at both model scales.
Success rates reach 77.07\% and 83.53\% with the 4B and
8B policies, respectively, demonstrating the effectiveness
of historical comparisons across model sizes.
On ALFWorld, the 8B policy achieves 91.90\% overall success,
with the highest scores on Look and joint-best
scores on Clean and Heat.

The reference-pool analysis in
Section~\ref{sec:past-rollout-analysis} further establishes the
value of retrieving comparisons from past rollouts.
With the same turn-selection rule and credit computation,
past-rollout references outperform references drawn from
either the current rollout group or the current rollout batch.
Thus, interactions accumulated across training provide
useful supervision beyond the comparisons available
in the current iteration.
Section~\ref{sec:credit-evaluation} examines how this
supervision evaluates current actions.
Given the same decision context and retrieved past turns,
higher-credit responses achieve higher mean continuation
success at all four evaluated checkpoints in both environments.
Together, these analyses support the two stages of our design:
retrieving useful past turns and using their action--outcome
relationships to distinguish current choices.

\paragraph{Results on Search QA.}
\textsc{Crisp} also achieves the highest average score on
Search QA, reaching 46.2 across seven benchmarks
(Table~\ref{tab:search_qa_results}).
This leading average covers both single-hop and multi-hop
QA, including five benchmarks beyond the NQ and HotpotQA
training datasets.
The results extend the effectiveness of historical
comparisons to search-based reasoning, where intermediate
actions determine which evidence becomes available for
answering a question.
By relating current actions to comparable past turns,
\textsc{Crisp} turns accumulated interactions into
supervision for these sequential information-gathering decisions.

\begin{table}[t]
\centering
\small
\setlength{\tabcolsep}{3pt}
\begin{tabular*}{\columnwidth}{@{\extracolsep{\fill}}lrr@{}}
\toprule
Command type & All turns & Nonzero $\Delta$ \\
             & ($n=421{,}344$) & ($n=23{,}197$) \\
\midrule
Navigation or inspection & 68.23 & 87.58 \\
\quad Navigation         & 56.96 & 69.44 \\
\quad Inspection         & 11.28 & 18.14 \\
Other commands           & 31.77 & 12.42 \\
\bottomrule
\end{tabular*}
\caption{Command shares (\%) among all ALFWorld turns and those receiving historical credit.}
\label{tab:alfworld-action-credit}
\end{table}

\begin{table}[t]
    \centering
    \small
    \resizebox{\columnwidth}{!}{%
        \begin{tabular}{@{}lcc@{}}
            \toprule
            Setting & Task Score & Success (\%) \\
            \midrule
            \textsc{Crisp}(Past Turns) 
                & $\mathbf{86.09} \pm 0.96$
                & $\mathbf{77.07} \pm 0.81$ \\
            Current rollout group
                & $83.19 \pm 0.98$
                & $72.20 \pm 0.87$ \\
            Current rollout batch
                & $85.24 \pm 0.44$
                & $74.53 \pm 0.23$ \\
            \bottomrule
        \end{tabular}%
    }
    \caption{Reference-pool ablation on WebShop with Qwen3-4B.
    \textsc{Crisp} uses past turns as references.
    Results are mean $\pm$ standard deviation.}
    \label{tab:webshop4b_ours_ablations}
\end{table}

\section{Analysis}
\subsection{Learning from Past Rollouts}
\label{sec:past-rollout-analysis}

\paragraph{Reference sources.}
We compare three sources of reference turns on WebShop with Qwen3-4B: the current rollout group, the current rollout batch, and past rollouts.
All variants use the same top-20\% entropy turn-selection rule and credit computation.
As shown in Table~\ref{tab:webshop4b_ours_ablations}, extending the reference pool from the current rollout group to the current rollout batch increases task score from 83.19 to 85.24 and success rate from 72.20\% to 74.53\%.
Using past turns as references, \textsc{Crisp} achieves the highest mean task score of 86.09 and success rate of 77.07\%, exceeding the current-batch variant by 0.85 score points and 2.54 percentage points, respectively.
These results suggest that drawing references from past rollouts can improve learning beyond comparisons restricted to the current rollout batch.

\paragraph{Credit coverage.}
We also examine which turns receive historical credit.
Across WebShop, ALFWorld, and Search QA, 5.51--7.23\% of all turns receive nonzero historical credit (Figure~\ref{fig:historical-credit-coverage}).
Among turns with zero GRPO base advantage, the corresponding fractions are 6.32\%, 6.61\%, and 11.44\%, respectively.
On WebShop, turns with zero GRPO base advantage account for 70.5\% of all turns receiving historical credit.
Historical credit therefore often provides a nonzero advantage adjustment where the GRPO base advantage is zero.

The action distribution further reveals where these adjustments are concentrated.
For Qwen3-8B on ALFWorld, navigation (\texttt{go to}) and inspection (\texttt{look}, \texttt{inventory}, and \texttt{examine}) account for 68.23\% of all turns but 87.58\% of turns receiving nonzero historical credit (Table~\ref{tab:alfworld-action-credit}).
Relative to their frequency, historical credit is thus concentrated on navigation and information gathering.
On WebShop with Qwen3-4B, entropy-based selection improves
success by 1.54 percentage points over random selection
at the same 20\% turn budget.
Further ablations on turn selection and credit budget,
together with computational costs, are reported in Appendix~\ref{app:additional-ablations}.

\subsection{Predicting Changes in Action Likelihood}

\begin{figure}[t]
    \centering
    \includegraphics[width=\columnwidth]{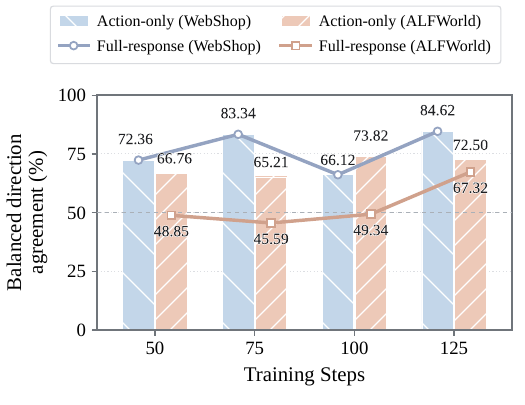}
    \caption{Balanced direction agreement for first-order changes in
    past-action log-probability with Qwen3-4B. Bars and lines denote
    \emph{action-only} and \emph{full-response} updates to the full model, respectively.
    The dashed line marks 50\%.}
    \label{fig:kernel-direction}
\end{figure}

\begin{table}[t]
    \centering
    \small
    \setlength{\tabcolsep}{4pt}
    \renewcommand{\arraystretch}{1.08}
    \begin{tabular*}{\columnwidth}{@{\extracolsep{\fill}}lcc@{}}
        \toprule
        Update setting & WebShop & ALFWorld \\
        \midrule
        Output head, action only  & $0.710$ & $0.571$  \\
        Full model, action only   & $0.550$ & $0.177$  \\
        Full model, full response & $0.230$ & $-0.021$ \\
        \bottomrule
    \end{tabular*}
    \caption{
        Mean within-turn Spearman correlation between kernel scores
        and first-order changes in past-action log-probability.
        All settings use the same current turns, past actions,
        and same checkpoint within each environment.
    }
    \label{tab:kernel-update-scope}
\end{table}

\begin{figure*}[t]
    \centering
    \includegraphics[width=\textwidth]{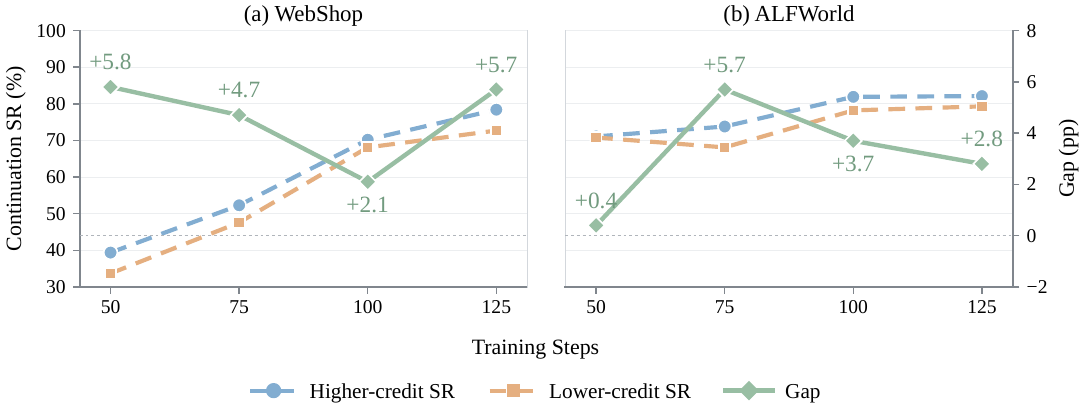}
    \caption{Continuation success with Qwen3-4B for higher- and
    lower-credit responses from the same decision context.
    Success rates and their gap use the left and right axes,
    respectively.}
    \label{fig:credit-continuation}
\end{figure*}

We test whether the action kernel predicts how reinforcing
a current action changes the likelihood of past actions.
On WebShop and ALFWorld, we probe Qwen3-4B at training steps
50, 75, 100, and 125.
We compare action-only and full-response objectives using
full-model gradients on the same current turns and past actions,
with a shared response-length normalization.
We compute first-order changes in mean action-token
log-probability under the past actions' original token prefixes.
Balanced direction agreement measures whether the kernel
correctly predicts increases or decreases; scores above 50\%
indicate better-than-chance prediction.

Figure~\ref{fig:kernel-direction} shows balanced direction
agreement above 50\% under action-only objectives at all four
checkpoints in both environments.
Agreement ranges from 66.12--84.62\% on WebShop and
65.21--73.82\% on ALFWorld.
WebShop shows the same agreement under full-response objectives.
On ALFWorld, isolating action reinforcement yields higher agreement
at every checkpoint, by 5.18--24.48 percentage points.

To connect these predictions to the kernel's construction,
we compare three update settings: action-only updates at an
independent output head, action-only updates to the full model,
and full-response updates to the full model.
The checkpoint, current turns, and past actions are fixed
within each environment.
Table~\ref{tab:kernel-update-scope} reports mean within-turn
Spearman correlations with first-order log-probability changes.
Positive correlations indicate that larger kernel scores tend
to accompany more positive changes; values closer to one
indicate more consistent ordering.
The strongest correspondence occurs under output-head action
updates, with correlations of 0.710 on WebShop and 0.571 on
ALFWorld, consistent with the kernel's construction from
output-head action gradients.

To first order, reinforcing a current action changes a past
action's log-probability through the inner product of their
gradients \citep{ren2025learning}.
The kernel estimates this alignment using normalized
output-head action gradients.
The controlled comparisons separate this action relationship
from the effects of updating model representations and
reinforcing non-action tokens.
Together, these probes connect the kernel's action compatibility
to first-order probability changes under action-only reinforcement.
This connection provides a policy-conditioned basis for comparing
current and past actions when assigning historical credit.

\subsection{Historical Credit and Continuation Success}
\label{sec:credit-evaluation}

We examine whether historical credit distinguishes current responses
by their continuation success.
On WebShop and ALFWorld with Qwen3-4B, we evaluate checkpoints
at training steps 50, 75, 100, and 125.
For each selected decision context, we score two responses
against the same retrieved past turns.
Before executing each response, we restore the same pre-turn
environment state and estimate its success rate through repeated
continuations with the corresponding policy frozen.
The evaluation comprises 12,176 continuation rollouts in total.
Figure~\ref{fig:credit-continuation} reports the mean success rates
of higher- and lower-credit responses for comparisons with valid,
unequal credit scores.

Higher-credit responses achieve higher observed mean success rates
at all four checkpoints in both environments.
The gaps range from 2.1 to 5.8 percentage points on WebShop
and from 0.4 to 5.7 points on ALFWorld.
The positive ordering is observed across training stages,
although its magnitude varies, with only a small difference
on ALFWorld at step 50.

Across the four checkpoints, historical credit distinguishes
the two responses in 87 of 389 valid comparisons on WebShop
(22.4\%) and 286 of 373 on ALFWorld (76.7\%).
The main analysis covers 8--10 tasks per checkpoint on WebShop
and 16 on ALFWorld.
The centered construction permits ties, for example when all
retrieved past turns have the same rollout outcome.
The success-rate gaps therefore characterize separation where
historical credit expresses a preference, while the comparison
counts indicate how often that preference is available.

\section{Conclusion}
\label{sec:conclusion}

We presented \method{}, which expands step-level supervision
beyond the current rollout group by using past turns as
comparison evidence for current actions.
It combines retrieval of comparable decision contexts with
a policy-conditioned action kernel to construct signed
historical credit.
Our local output-head analysis connects action compatibility
to the change in a past action's log-probability when the
current action is reinforced.
We further show that historical credit is proportional to
a weighted covariance between action compatibility and
rollout outcomes.
Its sign reflects whether the current action aligns more
strongly with actions from successful or failed rollouts.
Experiments on WebShop, ALFWorld, and Search QA demonstrate
competitive performance.
Together, our theoretical and empirical analyses support
a central insight: the same retrieved past turns can provide
positive credit for one current action and negative credit
for another, making historical feedback specific to the
action being evaluated.
\clearpage

\section*{Limitations}

\paragraph{Availability of informative comparisons.}
Historical credit depends on whether the memory contains
comparable past turns whose actions and rollout outcomes
provide an informative contrast.
When all retrieved turns share the same rollout outcome,
the historical increment is zero and the update uses the
base advantage.
The availability of historical supervision therefore varies
with the retrieved evidence.
Selecting and retaining past turns according to the
comparisons they can provide is a promising direction
for improving this coverage.

\paragraph{Scope of action comparison.}
Our kernel has a local output-head interpretation with
hidden representations held fixed.
The actual policy updates optimize the full model and
complete responses, so representation changes and
non-action tokens also affect action probabilities,
as illustrated by our update-scope analysis.
Incorporating these contributions into an efficient
action kernel could make historical comparisons more
closely reflect the full optimization objective.

\paragraph{Computational budget.}
Summarizing decision contexts, retrieving past turns,
and comparing actions under the current policy add
computation during training.
Our turn budget controls the extent of historical
comparison and provides a configurable trade-off
between performance and computation.
Adapting this budget to the available evidence and
the current turn's need for additional comparisons
is a natural extension of the fixed-budget settings
studied here.
\bibliography{references}

@article{zhao2026towards,
  title={Towards better agents for multi-turn user interaction: The next user turn is more than context},
  author={Zhao, Yiwen and Wen, Zhihao and Mao, Yuchen and Jiang, Mingxuan and Hu, Yihao and Wang, Pan and Zhang, Xin and Wu, Wei},
  journal={arXiv preprint arXiv:2608.17499},
  year={2026}
}

@inproceedings{ren2025learning,
  title={Learning dynamics of llm finetuning},
  author={Ren, Yi and Sutherland, Danica},
  booktitle={International Conference on Learning Representations},
  volume={2025},
  pages={70523--70563},
  year={2025}
}

@article{wang2025spa,
  title={SPA-RL: Reinforcing LLM Agents via Stepwise Progress Attribution},
  author={Wang, Hanlin and Leong, Chak Tou and Wang, Jiashuo and Wang, Jian and Li, Wenjie},
  journal={arXiv preprint arXiv:2505.20732},
  year={2025}
}

@misc{bright2025matrix,
  title         = {Matrix Calculus (for Machine Learning and Beyond)},
  author        = {Bright, Paige and Edelman, Alan and Johnson, Steven G.},
  year          = {2025},
  eprint        = {2501.14787},
  archivePrefix = {arXiv},
  primaryClass  = {math.HO},
  url           = {https://arxiv.org/abs/2501.14787}
}

@inproceedings{wang2026enhancing,
  title={Enhancing LLM-based Search Agents via Contribution Weighted Group Relative Policy Optimization},
  author={Wang, Junzhe and Xi, Zhiheng and Yang, Yajie and Luo, Hao and Dou, Shihan and Gui, Tao and Zhang, Qi},
  booktitle={Proceedings of the 64th Annual Meeting of the Association for Computational Linguistics (Volume 1: Long Papers)},
  pages={31704--31718},
  year={2026}
}

@inproceedings{pham2013fast,
  title     = {Fast and Scalable Polynomial Kernels via Explicit Feature Maps},
  author    = {Pham, Ninh and Pagh, Rasmus},
  booktitle = {Proceedings of the 19th ACM SIGKDD International Conference
               on Knowledge Discovery and Data Mining},
  year      = {2013},
  pages     = {239--247},
  publisher = {Association for Computing Machinery},
  doi       = {10.1145/2487575.2487591}
}

@inproceedings{diao2018sketching,
  title     = {Sketching for {Kronecker} Product Regression and {P}-splines},
  author    = {Diao, Huaian and Song, Zhao and Sun, Wen and Woodruff, David},
  booktitle = {Proceedings of the Twenty-First International Conference
               on Artificial Intelligence and Statistics},
  year      = {2018},
  series    = {Proceedings of Machine Learning Research},
  volume    = {84},
  pages     = {1299--1308},
  publisher = {PMLR},
  url       = {https://proceedings.mlr.press/v84/diao18a.html}
}

@misc{wang2026rtmc,
  title         = {{RTMC}: Step-Level Credit Assignment via Rollout Trees},
  author        = {Wang, Tao and Zheng, Suhang and Xu, Xiaoxiao},
  year          = {2026},
  eprint        = {2604.11037},
  archivePrefix = {arXiv},
  primaryClass  = {cs.LG},
  url           = {https://arxiv.org/abs/2604.11037}
}

@misc{yao2026graft,
  title         = {Back to the Definition: Estimating Step-Level Advantages
                   via Trajectory Graphs for Agentic Reinforcement Learning},
  author        = {Yao, Xincheng and Fu, Haobo and Liu, Weiming
                   and Zhang, Chongyang},
  year          = {2026},
  eprint        = {2609.28963},
  archivePrefix = {arXiv},
  primaryClass  = {cs.AI},
  url           = {https://arxiv.org/abs/2609.28963}
}

@misc{zhang2026t2spo,
  title = {{T2SPO}: Trajectory-to-Step Policy Optimization for Agentic Reinforcement Learning},
  author = {Zhang, Bo-Wen and He, Junwei and Liu, Maoqi and Li, Feiran
            and Lv, Song-Lin and Ma, Wentao and Lin, Rongyi
            and Zhong, Shuhan and Guo, Lan-Zhe},
  year = {2026},
  eprint = {2610.00388},
  archivePrefix = {arXiv},
  url = {https://arxiv.org/abs/2610.00388}
}

@inproceedings{wei-etal-2025-webagent,
  author    = {Wei, Zhepei and Yao, Wenlin and Liu, Yao and Zhang, Weizhi and
               Lu, Qin and Qiu, Liang and Yu, Changlong and Xu, Puyang and
               Zhang, Chao and Yin, Bing and Yun, Hyokun and Li, Lihong},
  title     = {{WebAgent-R1}: Training Web Agents via End-to-End Multi-Turn Reinforcement Learning},
  booktitle = {Proceedings of the 2025 Conference on Empirical Methods in Natural Language Processing},
  year      = {2025},
  month     = nov,
  address   = {Suzhou, China},
  publisher = {Association for Computational Linguistics},
  pages     = {7909--7928},
  doi       = {10.18653/v1/2025.emnlp-main.401},
  url       = {https://aclanthology.org/2025.emnlp-main.401/}
}

@inproceedings{jin2025search,
  author    = {Jin, Bowen and Zeng, Hansi and Yue, Zhenrui and Yoon, Jinsung and
               Ar{\i}k, Sercan {\"O}. and Wang, Dong and Zamani, Hamed and Han, Jiawei},
  title     = {{Search-R1}: Training {LLMs} to Reason and Leverage Search Engines with Reinforcement Learning},
  booktitle = {Second Conference on Language Modeling},
  year      = {2025},
  url       = {https://openreview.net/forum?id=Rwhi91ideu}
}

@inproceedings{bai2024digirl,
  title = {{DigiRL}: Training In-The-Wild Device-Control Agents with Autonomous Reinforcement Learning},
  author = {Bai, Hao and Zhou, Yifei and Cemri, Mert and Pan, Jiayi and Suhr, Alane and Levine, Sergey and Kumar, Aviral},
  booktitle = {Advances in Neural Information Processing Systems},
  volume = {37},
  year = {2024},
  doi = {10.52202/079017-0397},
  url = {https://proceedings.neurips.cc/paper_files/paper/2024/hash/1704ddd0bb89f159dfe609b32c889995-Abstract.html}
}

@inproceedings{liu2026empo2,
  title = {Exploratory Memory-Augmented {LLM} Agent via Hybrid On- and Off-Policy Optimization},
  author = {Liu, Zeyuan and Kim, Jeonghye and Luo, Xufang and Li, Dongsheng and Yang, Yuqing},
  booktitle = {The Fourteenth International Conference on Learning Representations},
  year = {2026},
  url = {https://openreview.net/forum?id=UOzxviKVFO}
}

@inproceedings{li2026ecpo,
  title = {When Denser Credit Is Not Enough: Evidence-Calibrated Policy Optimization for Long-Horizon {LLM} Agent Training},
  author = {Li, Yuanfan and Zhou, Qi and Duan, Wenjing and Chen, Lu},
  booktitle = {Proceedings of the 2026 Conference on Empirical Methods in Natural Language Processing},
  year = {2026},
  month = oct,
  address = {Budapest, Hungary},
  publisher = {Association for Computational Linguistics},
  pages = {3948--3965},
  doi = {10.18653/2026.emnlp-main.172},
  url = {https://aclanthology.org/2026.emnlp-main.172/}
}

@inproceedings{zheng-etal-2026-gradients,
  title = {Gradients Know What Outcomes Don{'}t: Unlocking Reinforcement Learning for {LLM} Reasoning with Gradient-Aligned Rewards},
  author = {Zheng, Leqi and Su, Jinbo and Niu, Fang and Wang, Chaokun and Wang, Weiping and Zhang, Jiajun and Yan, Shannan and Wu, Jie and Kang, Zhaolu and Fu, Rong and Zhang, Hang},
  booktitle = {Proceedings of the 2026 Conference on Empirical Methods in Natural Language Processing},
  year = {2026},
  month = oct,
  address = {Budapest, Hungary},
  publisher = {Association for Computational Linguistics},
  pages = {13686--13706},
  doi = {10.18653/2026.emnlp-main.594},
  url = {https://aclanthology.org/2026.emnlp-main.594/}
}

@inproceedings{wang2026slea,
  title = {{SLEA-RL}: Step-Level Experience Augmented Reinforcement Learning for Multi-Turn Agentic Training},
  author = {Wang, Prince Zizhuang and Jiang, Shuli},
  booktitle = {Advances in Neural Information Processing Systems},
  year = {2026},
  note = {To appear},
  url = {https://arxiv.org/abs/2603.18079}
}

@article{albalak2023improving,
  title={Improving few-shot generalization by exploring and exploiting auxiliary data},
  author={Albalak, Alon and Raffel, Colin A and Wang, William Yang},
  journal={Advances in Neural Information Processing Systems},
  volume={36},
  pages={24754--24780},
  year={2023}
}

@article{xia2024less,
  title={Less: Selecting influential data for targeted instruction tuning},
  author={Xia, Mengzhou and Malladi, Sadhika and Gururangan, Suchin and Arora, Sanjeev and Chen, Danqi},
  journal={arXiv preprint arXiv:2402.04333},
  year={2024}
}

@article{gonzalez2003instance,
  author  = {Gonzalez, Cleotilde and Lerch, Javier F.
             and Lebiere, Christian},
  title   = {Instance-based learning in dynamic decision making},
  journal = {Cognitive Science},
  year    = {2003},
  volume  = {27},
  number  = {4},
  pages   = {591--635},
  doi     = {10.1207/s15516709cog2704_2},
  url     = {https://doi.org/10.1207/s15516709cog2704_2}
}

@inproceedings{feng2025gigpo,
  title         = {Group-in-Group Policy Optimization for {LLM} Agent Training},
  author        = {Feng, Lang and Xue, Zhenghai and Liu, Tingcong and An, Bo},
  booktitle     = {Advances in Neural Information Processing Systems},
  volume        = {38},
  year          = {2025},
  doi           = {10.52202/085713-1544},
  url           = {https://proceedings.neurips.cc/paper_files/paper/2025/hash/420c9f777c0b4f78d515e53cf74d58b2-Abstract-Conference.html}
}

@misc{shao2024deepseekmath,
  title = {{DeepSeekMath}: Pushing the Limits of Mathematical Reasoning in Open Language Models},
  author = {Shao, Zhihong and Wang, Peiyi and Zhu, Qihao and Xu, Runxin and Song, Junxiao and Bi, Xiao and Zhang, Haowei and Zhang, Mingchuan and Li, Y. K. and Wu, Y. and Guo, Daya},
  year = {2024},
  eprint = {2402.03300},
  archivePrefix = {arXiv},
  primaryClass = {cs.CL},
  doi = {10.48550/arXiv.2402.03300},
  url = {https://arxiv.org/abs/2402.03300}
}

@misc{xia2026skillrl,
  title = {{SkillRL}: Evolving Agents via Recursive Skill-Augmented Reinforcement Learning},
  author = {Xia, Peng and Chen, Jianwen and Wang, Hanyang and Liu, Jiaqi and Zeng, Kaide and Wang, Yu and Han, Siwei and Zhou, Yiyang and Zhao, Xujiang and Chen, Haifeng and Zheng, Zeyu and Xie, Cihang and Yao, Huaxiu},
  year = {2026},
  eprint = {2602.08234},
  archivePrefix = {arXiv},
  primaryClass = {cs.LG},
  doi = {10.48550/arXiv.2602.08234},
  url = {https://arxiv.org/abs/2602.08234v1},
  note = {Version 1}
}

@inproceedings{yao2022webshop,
  title = {{WebShop}: Towards Scalable Real-World Web Interaction with Grounded Language Agents},
  author = {Yao, Shunyu and Chen, Howard and Yang, John and Narasimhan, Karthik},
  booktitle = {Advances in Neural Information Processing Systems},
  volume = {35},
  year = {2022},
  url = {https://papers.nips.cc/paper_files/paper/2022/hash/82ad13ec01f9fe44c01cb91814fd7b8c-Abstract-Conference.html}
}

@inproceedings{shridhar2021alfworld,
  title = {{ALFWorld}: Aligning Text and Embodied Environments for Interactive Learning},
  author = {Shridhar, Mohit and Yuan, Xingdi and C{\^o}t{\'e}, Marc-Alexandre and Bisk, Yonatan and Trischler, Adam and Hausknecht, Matthew},
  booktitle = {International Conference on Learning Representations},
  year = {2021},
  url = {https://openreview.net/pdf?id=0IOX0YcCdTn}
}

@misc{zhang2026memrl,
  title = {{MemRL}: Self-Evolving Agents via Runtime Reinforcement Learning on Episodic Memory},
  author = {Zhang, Shengtao and Wang, Jiaqian and Zhou, Ruiwen and Liao, Junwei and Feng, Yuchen and Li, Zhuo and Zheng, Yujie and Zhang, Weinan and Wen, Ying and Li, Zhiyu and Xiong, Feiyu and Qi, Yutao and Tang, Bo and Wen, Muning},
  year = {2026},
  eprint = {2601.03192},
  archivePrefix = {arXiv},
  primaryClass = {cs.CL},
  doi = {10.48550/arXiv.2601.03192},
  url = {https://arxiv.org/abs/2601.03192v2},
  note = {Version 2}
}

@inproceedings{shinn2023reflexion,
  title = {{Reflexion}: Language Agents with Verbal Reinforcement Learning},
  author = {Shinn, Noah and Cassano, Federico and Gopinath, Ashwin and Narasimhan, Karthik and Yao, Shunyu},
  booktitle = {Advances in Neural Information Processing Systems},
  volume = {36},
  year = {2023},
  url = {https://papers.neurips.cc/paper_files/paper/2023/hash/1b44b878bb782e6954cd888628510e90-Abstract-Conference.html}
}

@inproceedings{jaakkola1998exploiting,
  author = {Jaakkola, Tommi S. and Haussler, David},
  title = {Exploiting Generative Models in Discriminative Classifiers},
  booktitle = {Advances in Neural Information Processing Systems},
  volume = {11},
  pages = {487--493},
  year = {1998},
  url = {https://papers.nips.cc/paper_files/paper/1998/hash/db1915052d15f7815c8b88e879465a1e-Abstract.html}
}

@inproceedings{pruthi2020estimating,
  author = {Pruthi, Garima and Liu, Frederick and Kale, Satyen and Sundararajan, Mukund},
  title = {Estimating Training Data Influence by Tracing Gradient Descent},
  booktitle = {Advances in Neural Information Processing Systems},
  volume = {33},
  year = {2020},
  url = {https://proceedings.neurips.cc/paper_files/paper/2020/hash/e6385d39ec9394f2f3a354d9d2b88eec-Abstract.html}
}
\clearpage
\appendix
\section{Mathematical Properties of Action Compatibility and Historical Credit}
\label{app:kernel}
We separate three objects: the output-head proxy with fixed hidden inputs, the credit computed from sketch similarities, and the full model's PPO update. Proposition~\ref{prop:head-compatibility} analyzes the proxy; Proposition~\ref{prop:historical-credit} analyzes the credit estimator. The equalities and zero-value conclusions hold in exact arithmetic. The optimizer receives the increment on the current full response through Equation~\ref{eq:final-advantage}.

Fix the pre-update policy $\pi_s$. Each current or historical action remains in its own original token context. Write $h_{iu}\in\mathbb R^d$ for the current-policy head input predicting recorded token $a_{iu}$ at position $u\in A_i$, and abbreviate $G_i=G_s(A_i)$. Holding these inputs fixed, introduce an independent head variable $U\in\mathbb R^{V\times d}$ and fixed bias $b_s\in\mathbb R^V$ (zero for a bias-free head). Define
\begin{equation}
\begin{aligned}
p_{iu}(U)&=\operatorname{softmax}(Uh_{iu}+b_s),\\
L_i(U)&=\sum_{u\in A_i}\log p_{iu}(U)_{a_{iu}}.
\end{aligned}
\label{eq:proxy-likelihood}
\end{equation}
The action span and all prefixes are fixed in this function. Thus $L_i$ is a sum of token log-probabilities, not an average or a sum of individually normalized token gradients. Let $p_{iu}=p_{iu}(U_s)$ at the current head $U_s$. We use $\|\cdot\|_2$ for Euclidean vector norms and spectral matrix norms, and $\|\cdot\|_F$ for Frobenius matrix norms; matrix inner products are Frobenius.

\begin{proposition}[Local output-head compatibility]
\label{prop:head-compatibility}
For each $k\in\{i,j\}$, the output-head gradient is
\begin{equation}
G_k=\nabla_U L_k(U_s)
   =\sum_{u\in A_k}(e_{a_{ku}}-p_{ku})h_{ku}^{\top}.
\label{eq:proxy-score}
\end{equation}
The gradient of $L_k$ is globally $\beta_k$-Lipschitz
with respect to the Frobenius norm, where
\begin{equation}
\beta_k=\frac12\sum_{u\in A_k}\|h_{ku}\|_2^2
\label{eq:head-smoothness}
\end{equation}
is a valid Lipschitz constant.
Consequently, for $U'=U_s+\eta G_j$ with $\eta>0$,
\begin{equation}
\begin{aligned}
L_i(U')-L_i(U_s)
 &=\eta\langle G_i,G_j\rangle_F+R_{ij},\\
|R_{ij}|&\leq\frac{\beta_i\eta^2}{2}\|G_j\|_F^2.
\end{aligned}
\label{eq:head-taylor}
\end{equation}
When $G_i$ and $G_j$ are nonzero, define
\begin{equation}
K^{\mathrm{exact}}_{ij}
 =\frac{\langle G_i,G_j\rangle_F}
        {\|G_i\|_F\|G_j\|_F}.
\label{eq:head-cosine}
\end{equation}
The first-order term in Equation~\ref{eq:head-taylor} is then
$\eta\|G_i\|_F\|G_j\|_F K^{\mathrm{exact}}_{ij}$.
In particular, if $\alpha_{ij}=\langle G_i,G_j\rangle_F>0$,
then $L_i(U')>L_i(U_s)$ whenever
\begin{equation}
0<\eta<\frac{2\alpha_{ij}}{\beta_i\|G_j\|_F^2}.
\label{eq:positive-step}
\end{equation}
\end{proposition}

\begin{proof}
For a single token, the log-softmax can be written as
\[
\begin{aligned}
\log p_{ku}(U)_{a_{ku}}
 &=U_{a_{ku},:}h_{ku}+(b_s)_{a_{ku}}\\
 &\quad-\log\sum_{v=1}^V
   \exp\!\left(U_{v,:}h_{ku}+(b_s)_v\right).
\end{aligned}
\]
Differentiating with respect to $U$ gives
\[
\nabla_U\log p_{ku}(U)_{a_{ku}}
 =(e_{a_{ku}}-p_{ku}(U))h_{ku}^{\top}.
\]
Summing over $A_k$ and evaluating at $U_s$ proves
Equation~\ref{eq:proxy-score}.

For a probability vector $p$, define
$S(p)=\operatorname{diag}(p)-pp^{\top}$.
This matrix is positive semidefinite because
$x^{\top}S(p)x$ is the variance of the entries of $x$
under $p$.
In row $v$, both the diagonal entry and the sum of the
absolute off-diagonal entries equal $p_v(1-p_v)$.
Gershgorin's theorem therefore gives
\[
\|S(p)\|_2\leq\max_v 2p_v(1-p_v)\leq\frac12.
\]
For any head perturbation $Z\in\mathbb R^{V\times d}$,
the Hessian acts as
\[
\nabla^2 L_k(U)[Z]
 =-\sum_{u\in A_k}S(p_{ku}(U))Zh_{ku}h_{ku}^{\top}.
\]
Using the spectral bound above, the outer-product norm
identity, and $\|Zh\|_2\leq\|Z\|_F\|h\|_2$, we obtain
\[
\begin{aligned}
\|\nabla^2 L_k(U)[Z]\|_F
 &\leq\frac12\sum_{u\in A_k}
       \|Zh_{ku}\|_2\|h_{ku}\|_2\\
 &\leq\beta_k\|Z\|_F.
\end{aligned}
\]
This bound holds for every $U$.
Integrating the Hessian along the line segment between
any two heads establishes the stated global Lipschitz bound.

Set $D=\eta G_j$.
Taylor's theorem with integral remainder gives
\[
L_i(U_s+D)-L_i(U_s)
 =\langle G_i,D\rangle_F+R_{ij},
\]
where
\[
R_{ij}=\int_0^1(1-t)
 \bigl\langle D,\nabla^2L_i(U_s+tD)[D]\bigr\rangle_F
 \,dt.
\]
By Cauchy--Schwarz and the Hessian bound,
\[
\begin{aligned}
|R_{ij}|
 &\leq\int_0^1(1-t)\beta_i\|D\|_F^2\,dt\\
 &=\frac{\beta_i\eta^2}{2}\|G_j\|_F^2,
\end{aligned}
\]
which proves Equation~\ref{eq:head-taylor}.
Substituting the definition of $K^{\mathrm{exact}}_{ij}$
gives the stated first-order term.

Finally, suppose $\alpha_{ij}>0$.
Then $G_i,G_j\neq0$ and $\beta_i>0$, and
\[
L_i(U')-L_i(U_s)
 \geq\eta\alpha_{ij}
      -\frac{\beta_i\eta^2}{2}\|G_j\|_F^2.
\]
The right-hand side is strictly positive under
Equation~\ref{eq:positive-step}, completing the proof.
\end{proof}

The inner product is symmetric, so exchanging $i$ and $j$
gives the reciprocal interpretation: when $\alpha_{ij}>0$,
$L_j(U_s+\eta G_i)>L_j(U_s)$ whenever
\[
0<\eta<\frac{2\alpha_{ij}}{\beta_j\|G_i\|_F^2}.
\]
Both directions concern an independent output head with
fixed hidden inputs; $U$ is treated as independent even
when the model shares its input and output embeddings.
The increase concerns the product of the recorded
action-token conditional probabilities; individual token
probabilities may change in different directions.

\paragraph{Implemented similarity.}
The scorer uses the saved prompt and response tokens,
attention mask, position identifiers, and action span
for each record. For a target action token $a_{iu}$ at
position $u$, the logits and head input $h_{iu}$ are
taken from predictor position $u-1$.
Full-vocabulary probabilities $p_{iu}$ are computed from
raw logits at temperature 1: attention masking determines
the causal context, and the action mask selects target
positions; neither restricts the vocabulary nor applies
a sampling filter to this softmax.
Current and historical features are computed under the
same pre-update policy $\pi_s$, each in its original
token context. Cached features are reusable within the
same policy revision and recorded trace; historical
actions are not executed in the current environment.

TensorSketch linearly compresses the summed token outer
products before action-level normalization.
For block $b$, let $\mathrm{CS}_v^b$ and
$\mathrm{CS}_h^b$ denote fixed CountSketch maps for the
vocabulary and hidden dimensions, shared across current
and historical records. With $r_{iu}=e_{a_{iu}}-p_{iu}$,
the block is
\begin{equation}
\begin{aligned}
v_{iu}^b&=\mathrm{CS}_v^b(r_{iu}),\quad
z_{iu}^b=\mathrm{CS}_h^b(h_{iu}),\\
s_b(A_i)&=\sum_{u\in A_i}\mathrm{IFFT}\!\left(
 \mathrm{FFT}(v_{iu}^b)\odot\mathrm{FFT}(z_{iu}^b)\right).
\end{aligned}
\end{equation}
Here, $\odot$ denotes elementwise multiplication.
Four blocks of 4096 dimensions, constructed with a fixed
projection seed, are concatenated and normalized once
for the complete action. There is no per-token cosine
normalization. The implemented $K_{ij}$ in
Equation~\ref{eq:action-kernel} is the cosine of these
action sketch vectors, numerically clipped to $[-1,1]$.
The feature builder first rejects numerically unresolved
or near-zero uncompressed score norms, then checks the
projected norm for nonfinite or near-zero values.
Rejected features are not assigned a cosine.
In Proposition~\ref{prop:head-compatibility},
$K^{\mathrm{exact}}_{ij}$ is the cosine of the
uncompressed output-head gradients and is defined only
when both gradients are nonzero; the implemented
$K_{ij}$ uses the sketch vectors described above.

\paragraph{Historical credit.}
Fix a current turn $i$ with a valid action feature.
Let $\mathcal H_i$ be a finite set of valid retrieved
records with defined compatibility scores and finite,
strictly positive drift weights, and assume
$n_i=|\mathcal H_i|\geq2$.
For each $j\in\mathcal H_i$, let $Y_j\in\{0,1\}$ denote
the historical episode's terminal success, let $\omega_j>0$
be its drift weight, and let $K_{ij}\in[-1,1]$ be
the implemented action compatibility. Write
$k_{ij}=K^+_{ij}=\max(K_{ij},0)$.
All sums below are over $j\in\mathcal H_i$.
Valid records with $K_{ij}\leq0$ remain in $\mathcal H_i$;
their compatibility multiplier $k_{ij}$ is zero.
Define
\begin{equation}
\begin{aligned}
W_i&=\sum_j\omega_j,\qquad q_{ij}=\omega_j/W_i,\\
p_i&=\sum_j q_{ij}Y_j=\bar Y_i.
\end{aligned}
\label{eq:credit-distribution}
\end{equation}
The normalized weights define a probability distribution
$q_i$ on $\mathcal H_i$.
The baseline $p_i$ uses record weights $\omega_j$ alone,
and $W_i/n_i=\bar\omega_i$ is the mean record weight
used in the main text.

\begin{proposition}[Centered historical credit]
\label{prop:historical-credit}
The raw historical credit in Equation~\ref{eq:raw-credit}
satisfies
\begin{equation}
\begin{aligned}
C_i&=\frac1{n_i}\sum_j\omega_j k_{ij}(Y_j-p_i)\\
   &=\frac{W_i}{n_i}\operatorname{Cov}_{q_i}(k_{ij},Y_j).
\end{aligned}
\label{eq:credit-covariance}
\end{equation}
When $0<p_i<1$, define the weighted mean compatibilities
for successful and failed episodes as
\begin{equation}
\begin{aligned}
\mu_{i,\mathrm{succ}}
 &=\frac{\sum_j\omega_jY_j k_{ij}}{W_ip_i},\\
\mu_{i,\mathrm{fail}}
 &=\frac{\sum_j\omega_j(1-Y_j)k_{ij}}{W_i(1-p_i)}.
\end{aligned}
\label{eq:credit-class-means}
\end{equation}
Then
\begin{equation}
C_i=\frac{W_i}{n_i}p_i(1-p_i)
    \bigl(\mu_{i,\mathrm{succ}}-\mu_{i,\mathrm{fail}}\bigr).
\label{eq:credit-binary}
\end{equation}
Thus, when both outcome classes are present, $C_i$ has
the same sign as
$\mu_{i,\mathrm{succ}}-\mu_{i,\mathrm{fail}}$.
If $p_i\in\{0,1\}$, or if $k_{ij}$ is constant over
$\mathcal H_i$, then $C_i=0$.
For all $p_i\in[0,1]$,
\begin{equation}
|C_i|\leq\frac{W_i}{n_i}p_i(1-p_i)
      \leq\frac{W_i}{4n_i}.
\label{eq:credit-bound}
\end{equation}
If additionally $\omega_j\leq1$ for every record,
then $|C_i|\leq1/4$.
\end{proposition}

\begin{proof}
All expectations are finite sums under $q_i$.
Since $W_i>0$ and $p_i=\mathbb E_{q_i}[Y_j]$,
expanding the centered sum gives
\[
\begin{aligned}
\frac{n_i}{W_i}C_i
 &=\mathbb E_{q_i}[k_{ij}Y_j]
   -p_i\mathbb E_{q_i}[k_{ij}]\\
 &=\operatorname{Cov}_{q_i}(k_{ij},Y_j),
\end{aligned}
\]
which proves Equation~\ref{eq:credit-covariance}.

Suppose $0<p_i<1$.
Both outcome classes have positive total weight, so
the means in Equation~\ref{eq:credit-class-means}
are well defined.
Grouping the expectations by outcome yields
\[
\begin{aligned}
\mathbb E_{q_i}[k_{ij}Y_j]
 &=p_i\mu_{i,\mathrm{succ}},\\
\mathbb E_{q_i}[k_{ij}]
 &=p_i\mu_{i,\mathrm{succ}}
   +(1-p_i)\mu_{i,\mathrm{fail}}.
\end{aligned}
\]
Substituting into the covariance expression gives
\[
\operatorname{Cov}_{q_i}(k_{ij},Y_j)
 =p_i(1-p_i)
  \bigl(\mu_{i,\mathrm{succ}}-\mu_{i,\mathrm{fail}}\bigr),
\]
and hence Equation~\ref{eq:credit-binary}.
Its coefficient $W_ip_i(1-p_i)/n_i$ is strictly
positive, which establishes the sign statement.

If $p_i=0$, positivity of the record weights forces
$Y_j=0$ for every $j\in\mathcal H_i$.
Likewise, $p_i=1$ forces $Y_j=1$ for every record.
In either case, each centered outcome $Y_j-p_i$ is
zero, so the original credit sum gives $C_i=0$.
If instead $k_{ij}=c$ for all $j\in\mathcal H_i$, then
\[
C_i=\frac{c}{n_i}
    \left(\sum_j\omega_jY_j-p_iW_i\right)=0.
\]

Since $0\leq k_{ij}\leq1$, both class means lie in
$[0,1]$ whenever $0<p_i<1$.
Their difference therefore has absolute value at most
one, and Equation~\ref{eq:credit-binary} gives
\[
|C_i|\leq\frac{W_i}{n_i}p_i(1-p_i).
\]
The same inequality holds at $p_i=0$ and $p_i=1$,
where both sides are zero.
Using $p_i(1-p_i)\leq1/4$ proves
Equation~\ref{eq:credit-bound}.
Finally, if every $\omega_j\leq1$, then $W_i\leq n_i$,
which yields $|C_i|\leq1/4$.
\end{proof}

For the drift rule $\omega_j=(1+d_j)^{-1}$ used in
the main text, finite $d_j\geq0$ ensures
$0<\omega_j\leq1$, so the final bound applies.
These are algebraic identities on the fixed retrieved
set and do not require independent sampling.
The labels $Y_j$ describe historical episode outcomes;
they do not assert the correctness of individual actions.

\paragraph{Conditional effect of sketch approximation.}
We compare the raw-credit formulas in exact arithmetic,
using the same valid history set $\mathcal H_i$, labels
$Y_j$, and record weights $\omega_j$.
Let $K_{ij}$ denote the implemented sketch similarity,
and suppose that both $K_{ij}$ and
$K^{\mathrm{exact}}_{ij}$ are defined for every
$j\in\mathcal H_i$ and satisfy
\[
|K_{ij}-K^{\mathrm{exact}}_{ij}|\leq\varepsilon
\qquad (j\in\mathcal H_i)
\]
for some $\varepsilon\geq0$.
Write $k_{ij}=\max(K_{ij},0)$ and
$k^{\mathrm{exact}}_{ij}=\max(K^{\mathrm{exact}}_{ij},0)$.
Let $C_i^{\mathrm{exact}}$ be obtained from the same
raw-credit formula as $C_i$ by replacing $k_{ij}$ with
$k^{\mathrm{exact}}_{ij}$.
The normalized weights and baseline $p_i$ remain unchanged.

The positive-part map is 1-Lipschitz, so
$|k_{ij}-k^{\mathrm{exact}}_{ij}|\leq\varepsilon$.
Therefore,
\begin{equation}
\begin{aligned}
|C_i-C_i^{\mathrm{exact}}|
 &\leq\frac1{n_i}\sum_j\omega_j
      |k_{ij}-k^{\mathrm{exact}}_{ij}|\,|Y_j-p_i|\\
 &\leq\frac{\varepsilon}{n_i}
      \sum_j\omega_j|Y_j-p_i|\\
 &=2\varepsilon\frac{W_i}{n_i}p_i(1-p_i).
\end{aligned}
\label{eq:sketch-credit-error}
\end{equation}
For the final equality, successful records contribute
$W_ip_i(1-p_i)$ to the weighted absolute deviation,
and failed records contribute $W_i(1-p_i)p_i$.
At $p_i=0$ or $p_i=1$, both raw credits are zero.
The two credits have the same nonzero sign whenever
\[
|C_i^{\mathrm{exact}}|
 >2\varepsilon\frac{W_i}{n_i}p_i(1-p_i).
\]
This is a conditional sensitivity bound for raw credit
on a common valid history set. It does not establish
that the chosen sketch configuration satisfies a given
cosine-error bound, and it does not cover changes in
the valid history set.

\paragraph{Normalization and optimization.}
The set $\mathcal I_s$ in
Equation~\ref{eq:final-advantage} contains selected turns
with finite computed credit across the complete current
rollout batch, spanning task groups before optimizer
minibatching. Copied or padded rows and unavailable
credit are excluded, while computed zeros are retained.
For nonempty $\mathcal I_s$, let
$M_s=\max_{i\in\mathcal I_s}|C_i|$; set $M_s=0$ when
$\mathcal I_s$ is empty.
When $M_s>0$, the normalized increment
$\Delta_i=C_i/M_s$ satisfies
\[
\operatorname{sign}(\Delta_i)=\operatorname{sign}(C_i),
\qquad |\Delta_i|\leq1
\quad (i\in\mathcal I_s).
\]
If $\mathcal I_s$ is empty or $M_s=0$, all increments
are zero. Turns outside $\mathcal I_s$ also receive
zero increments.
These sign and magnitude statements concern the
historical increment; they do not determine the sign
of the final advantage $A_i^{\mathrm{base}}+\Delta_i$.

For fixed $\mathcal I_s$ and valid history sets,
multiplying all record weights for every supported turn
by the same $a\in(0,1)$ leaves each $p_i$ unchanged
and scales both $C_i$ and $M_s$ by $a$.
Consequently, every $\Delta_i$ is unchanged under the
normalization rule above, including its zero branch.
Thus, decreasing record weights need not decrease the
final normalized magnitude.
The bound $|C_i|\leq1/4$ controls the raw-credit scale;
it is not a calibrated confidence bound for $\Delta_i$.

These properties are stated in exact arithmetic.
In floating-point arithmetic, cancellation in the
centered sum can leave a small nonzero residual even
when compatibility is constant.
The stated normalization rule tests $M_s>0$ without
a near-zero tolerance, so residuals can be amplified
when they determine the batch maximum.
The zero-credit identities therefore do not by
themselves guarantee numerically zero increments.

\paragraph{Scope of the analysis.}
The use of log-likelihood gradients as representations
follows the score-based perspective of
\citet{jaakkola1998exploiting}; the first-order
gradient-inner-product argument is related to
\citet{pruthi2020estimating}.
Proposition~\ref{prop:head-compatibility} characterizes
local Euclidean output-head geometry with fixed hidden
inputs, while Proposition~\ref{prop:historical-credit}
establishes algebraic properties of credit on a finite
retrieved set.
The drift weights reweight historical records and are
not importance-sampling ratios.
These results do not establish causal action values,
off-policy unbiasedness, or monotonic return improvement
under full-model PPO updates.

\begin{table*}[t]
\centering
\small
\setlength{\tabcolsep}{4pt}
\renewcommand{\arraystretch}{1.04}
\begin{tabularx}{\textwidth}{@{}
  >{\raggedright\arraybackslash}p{0.32\textwidth}
  *{3}{>{\centering\arraybackslash}X}@{}}
\toprule
Setting & WebShop & ALFWorld & Search QA \\
\midrule
\multicolumn{4}{@{}l}{\textit{Model and environment}} \\
Backbone
  & Qwen3-4B / 8B & Qwen3-4B / 8B & Qwen2.5-7B-Instruct \\
Maximum interaction turns
  & 15 & 50 & 4 \\
Maximum prompt tokens
  & 4,096 & 2,048 & 4,096 \\
Maximum response tokens
  & 512 & 512 & 500 \\
Thinking mode
  & Disabled & Enabled & Enabled \\
\midrule
\multicolumn{4}{@{}l}{\textit{Optimization}} \\
Optimizer
  & AdamW & AdamW & AdamW \\
Learning rate
  & \texttt{1e-6} & \texttt{1e-6} & \texttt{1e-6} \\

PPO minibatch size
  & 64 & 256 & 256 \\
PPO ratio bounds
  & $[0.8,1.2]$ & $[0.8,1.2]$ & $[0.8,1.2]$ \\
\midrule
\multicolumn{4}{@{}l}{\textit{Rollout and sampling}} \\
Task groups per iteration
  & 16 & 16 & 256 \\
Trajectories per task group
  & 8 & 8 & 5 \\
Training temperature
  & 1.0 & 1.0 & 1.0 \\
\bottomrule
\end{tabularx}
\caption{Model, environment, optimization, and rollout settings shared by GRPO, GiGPO, SkillRL, ECPO, and \method\ within each task. Prompt and response token limits are per interaction turn.}
\label{tab:training-configuration}
\end{table*}

\section{Experimental Details}
\label{app:implementation}

\subsection{Rollout and Evaluation Settings}
\label{app:tasks-evaluation}

\paragraph{Rollout sampling.}
In the 1,000-product WebShop environment, each iteration samples 16 distinct goals uniformly from a pool of 6,134 and collects eight trajectories per goal.
ALFWorld uses 16 groups of eight trajectories from the training split, with a shared environment seed within each group.
For Search QA, each iteration samples 256 questions from the Search-R1 training set \nolinkurl{PeterJinGo/nq_hotpotqa_train} \citep{jin2025search} and collects five trajectories per question.

\paragraph{Interaction limits and scoring.}
Evaluation episodes allow up to 15 turns in WebShop and 50 in ALFWorld.
WebShop uses binary success for RL. At evaluation, we report both the mean environment score scaled to 0--100 and the percentage of episodes receiving full credit. Search QA allows four assistant actions and up to three searches, each retrieving three passages from Wiki-18 with E5-base-v2. We score the last complete \texttt{<answer>...</answer>} span by normalized exact match against the accepted answers.

\paragraph{Checkpoint evaluation.}
For WebShop and ALFWorld, we evaluate the iteration-150 checkpoint and report the mean and sample standard deviation across three evaluation seeds.
WebShop uses 500 tasks per seed, with identical task lists for both methods in the self-teaching comparison. ALFWorld uses all 140 \texttt{valid\_seen} tasks for both monitoring and final evaluation.
For Search QA, we evaluate the iteration-250 checkpoint once, using one trajectory per question.

\subsection{Training Configuration}
\label{app:training-configuration}

We train all RL methods (GRPO, GiGPO, SkillRL, ECPO, and \method) using the same task-specific settings listed in Table~\ref{tab:training-configuration}.

\subsection{Method and Baseline Details}
\label{app:method-baseline-details}

\paragraph{Historical credit.}

Within each task group, we rank turns by mean token entropy and retain the highest-entropy turns up to a task-specific budget. We use 20\% on WebShop and Search QA, where agents have at most 15 turns to explore products and make a purchase, or four turns to gather evidence and answer a question, respectively. On ALFWorld, a single household subgoal can span several navigation and manipulation steps within a 50-turn episode.
We therefore use a smaller budget of 10\% to keep historical credit focused on the highest-entropy decisions in these longer sequences.

\paragraph{GRPO and GiGPO.}
GRPO \citep{shao2024deepseekmath} uses the same training implementation with $\Delta_i=0$. GiGPO \citep{feng2025gigpo} matches observations exactly within each task group and uses mean-centered group advantages, a step-return discount of 0.95, and a step-advantage coefficient of 1.

\paragraph{SkillRL.}
Following \citet{xia2026skillrl}, we use cold-start SFT followed by RL with skill retrieval and periodic skill-bank updates. In our external-teacher comparison, SkillRL uses \texttt{qwen3.8-flash} to distill and refine skills from interaction trajectories, and \method\ uses the same model to summarize decision contexts for retrieval. In the WebShop/ALFWorld self-teaching comparison, each method uses its current policy for the corresponding role during RL.

\paragraph{ECPO.}
Following \citet{li2026ecpo}, we reuse the official advantage computation, combining evidence-calibrated action advantages with variance-based reliability gating. Within each task group, ECPO matches anchor observations exactly, groups canonical actions, and shrinks low-count action-return estimates toward the anchor mean. On both WebShop and ALFWorld, we retain mean--standard-deviation normalization and use a return discount of $\gamma=0.95$ and a step-advantage coefficient of $\omega=1$. We set the shrinkage strength to $\kappa=2$, the reliability-gating temperature to $\tau=2$, the depth threshold to $d_{\min}=7$, and the reliability floor to $\rho_{\min}=0.5$. The floor applies only to anchors satisfying the official validity criterion.

\subsection{ALFWorld SFT Data Construction}
\label{app:alfworld-sft}

\paragraph{Demonstration sampling.}
To broaden task coverage, we pool successful demonstrations from two teachers on the ALFWorld training split. \nolinkurl{Qwen/Qwen3-30B-A3B-Thinking-2507} contributes trajectories for 365 tasks and \texttt{qwen3.8-max} for 135 additional tasks, covering all six task types. The environment verifies task completion for every trajectory. Before sampling turns, we partition tasks so that related trials and tasks with identical normalized goals stay in the same split. We sample at most three turns per training task, retaining examples from both teachers across all six task types. This yields 1,000 training examples from 334 tasks and a separate development set of 32 examples from 16 tasks.

\paragraph{Supervised fine-tuning.}
Each example pairs the interaction context available before a decision, formatted as in RL, with the teacher's complete reasoning and action for that turn. We retain examples whose target action matches the action executed in the environment and compute the loss only on the target response and its EOS token. We fine-tune Qwen3-4B and Qwen3-8B on the same examples for two consecutive epochs with a learning rate of $10^{-6}$ and a global batch size of 16. For each backbone, \method, GRPO, GiGPO, SkillRL, ECPO, start RL from the same resulting checkpoint.

\section{Additional Ablations}
\label{app:additional-ablations}

%
%
%
%
%

\begin{table}[t]
    \centering
    \small
    \setlength{\tabcolsep}{3pt}
    \begin{tabular}{@{}lccc@{}}
        \toprule
        Setting & Task Score & Success (\%) & Time (h) \\
        \midrule
        Top entropy 20\%
            & $86.09 \pm 0.96$
            & $77.07 \pm 0.81$
            & $\mathbf{8.66}$ \\
        Top entropy 50\%
            & $87.42 \pm 1.31$
            & $79.27 \pm 1.85$
            & $14.15$ \\
        Top entropy 80\%
            & $\mathbf{89.99} \pm 0.96$
            & $\mathbf{80.93} \pm 1.22$
            & $18.77$ \\
        Random 20\%
            & $84.68 \pm 0.47$
            & $75.53 \pm 0.90$
            & $9.20$ \\
        \midrule
        GiGPO
            & $81.09 \pm 0.23$
            & $71.07 \pm 1.03$
            & $8.72$ \\
        SkillRL
            & $72.55 \pm 1.67$
            & $59.87 \pm 1.70$
            & $9.75$ \\
        \bottomrule
    \end{tabular}
    \caption{
        Turn-selection ablations for \method{} on WebShop
        with Qwen3-4B, with baseline training costs for reference.
        Top entropy 20\% is the default.
        Performance is reported as mean $\pm$ standard deviation.
    }
    \label{tab:turn-selection-cost}
\end{table}

\begin{figure*}[t]
    \centering
    \includegraphics[width=\textwidth]{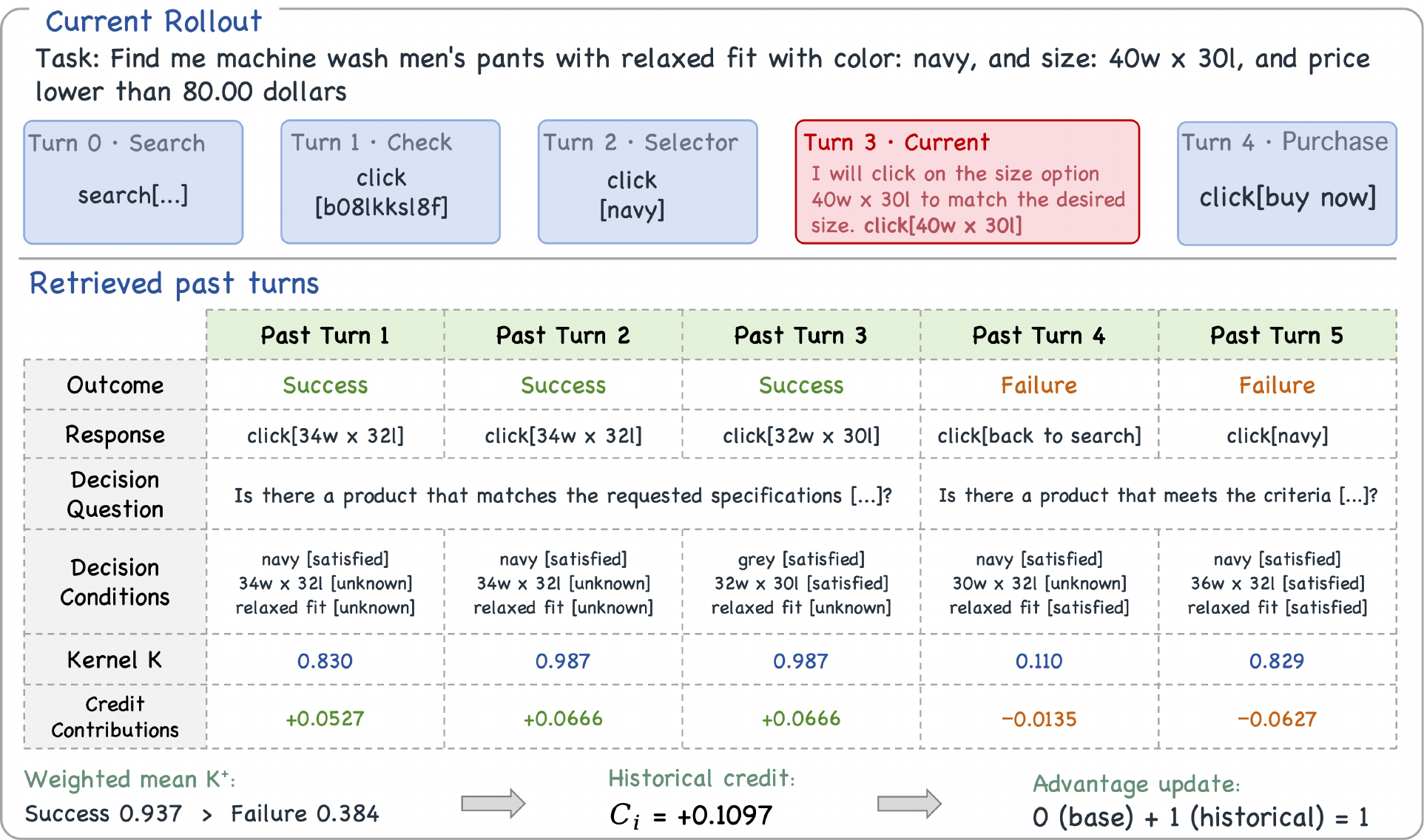}
    \caption{
        \textbf{A WebShop case study of \method{}.}
        The highlighted size-selection turn has zero base advantage
        and receives positive historical credit from five retrieved
        past turns.
        Decision contexts are abridged summaries, and success/failure
        labels denote rollout outcomes.
    }
    \label{fig:case-study}
\end{figure*}

\subsection{Turn Selection and Credit Budget}
\label{app:turn-selection-cost}

Table~\ref{tab:turn-selection-cost} examines how turn selection
and the fraction of turns selected for historical comparison
affect performance and training time on WebShop with Qwen3-4B.

\paragraph{Selecting informative turns.}
At the same 20\% turn budget, entropy-based selection improves
task score by 1.41 points and success rate by 1.54 percentage
points over random selection, with training times of 8.66
and 9.20 hours, respectively.
These results support prioritizing turns with greater policy
uncertainty when allocating historical comparisons.

\paragraph{Scaling the credit budget.}
Both task score and success rate increase across the three
evaluated entropy budgets.
Expanding the budget from 20\% to 50\% improves success rate
by 2.20 percentage points at $1.63\times$ the training time.
An 80\% budget achieves the highest task score and success rate,
improving over the default by 3.90 points and 3.86 percentage
points, respectively, at $2.17\times$ the training time.
Thus, broader historical comparison provides further task-level
gains, while the budget controls the associated computational cost.
We use 20\% as the default to balance performance and cost:
it requires 53.9\% less training time than the 80\% setting,
with a total of 8.66 hours, close to GiGPO's 8.72 hours.

\section{Case Study}
\label{app:case-study}

\paragraph{A current turn with zero base advantage.}
Figure~\ref{fig:case-study} traces historical credit for a WebShop
rollout generated by Qwen3-8B at checkpoint 100, using the current
policy for summarization and a top-entropy 20\% turn-selection budget.
The task requests machine-washable men's pants with a relaxed fit,
navy color, size \texttt{40w x 30l}, and a price below \$80.
The agent searches for products, opens a product page, selects navy,
chooses the requested size, and completes the purchase.
We focus on Turn~3, where the current response selects
\texttt{click[40w x 30l]}.
All eight rollouts in the current rollout group succeed with the
same return, giving this response a base advantage of zero.

\paragraph{Retrieving comparable past turns.}
The retrieved set contains five past turns from earlier training
iterations, including three from successful rollouts and two
from failed rollouts.
Their decision questions concern matching products to requested
specifications, while their decision conditions record the
requested attributes and their summarized status.
For example, Past Turns~1--2 concern navy pants in size
\texttt{34w x 32l}, whereas Past Turn~3 concerns grey pants
in size \texttt{32w x 30l}.
These differences preserve the requirements of each task while
allowing related product-selection decisions to enter the comparison.
The retrieved set also includes returning to search and selecting
a color, providing alternative behaviors whose relationship to
the current action is assessed by the kernel.

\paragraph{Comparing actions under the current policy.}
The policy-conditioned action kernel evaluates current and past
actions using their respective token prefixes.
The three size-selection actions receive kernel scores of
0.830, 0.987, and 0.987.
Past Turns~1--2 execute the same action string but receive different
scores, illustrating that compatibility depends on the action
in its own context.
Among the turns from failed rollouts, returning to search receives
a score of 0.110, while selecting navy receives 0.829.
The latter provides a useful contrast: high compatibility connects
a past action to the current choice, while its rollout outcome
determines the direction of its contribution after outcome centering.
Past Turn~5 consequently contributes $-0.0627$, retaining negative
evidence in the final aggregation.

\paragraph{Constructing credit and updating the policy.}
After drift weighting, the current action's mean compatibility
with actions from successful rollouts is 0.937, compared with
0.384 for failed rollouts.
Centering the outcomes by the retrieved set's weighted success rate,
$\bar{Y}_i=0.663$, and aggregating all five contributions yields
positive historical credit, $C_i=0.1097$.
The maximum absolute credit in the current rollout batch is also
$M_s=0.1097$, so the normalized increment is
$\Delta_i=C_i/M_s=1$.
Adding this increment gives the current response a final advantage
of $A_i^{\mathrm{final}}=0+1=1$.
This case illustrates how past turns can supply action-specific
supervision when the current rollout group provides no return contrast.
Decision-context retrieval establishes which past turns to compare,
and the association between action compatibility and rollout outcomes
determines how they inform the current update.
\end{document}